\documentclass[]{alaya}
\usepackage{textcomp}
\usepackage{stfloats}
\usepackage{url}
\usepackage{titlesec}
\usepackage{multirow}
\usepackage[sc]{mathpazo}
\usepackage{tikz}
\definecolor{vwseriesA}{HTML}{257DE0}
\definecolor{vwseriesB}{HTML}{F47230}
\definecolor{vwtext}{HTML}{191919}
\definecolor{vwtextsec}{HTML}{666666}
\definecolor{vwgrid}{HTML}{E6E6E6}
\definecolor{vwfloor}{HTML}{8C8C8C}
\usepackage{amsmath,amssymb}
\usepackage{colortbl}
\usepackage{natbib}
\usepackage{color}
\usepackage{booktabs} 
\usepackage{hyperref}
\usepackage{graphicx}
\usepackage{subcaption}
\RequirePackage{xspace}
\makeatletter
\DeclareRobustCommand\onedot{\futurelet\@let@token\@onedot}
\def\@onedot{\ifx\@let@token.\else.\null\fi\xspace}
\usepackage[skins,breakable]{tcolorbox}
\usepackage{array}
\usepackage[table]{xcolor}
\usepackage{caption}
\definecolor{headerpurple}{HTML}{d8d2fc}
\definecolor{rowgray}{gray}{0.95}

\makeatother

\definecolor{adptorange}{RGB}{248, 205, 172}
\definecolor{cmpblue}{RGB}{189, 215, 238}

\definecolor{our_red}{RGB}{232,157,160}
\definecolor{our_blue}{RGB}{136,206,230}
\definecolor{our_orange}{RGB}{246,200,168}
\definecolor{our_green}{RGB}{178,211,164}

\definecolor{attn_code0}{RGB}{247,215,200}
\definecolor{attn_code1}{RGB}{238,169,139}
\definecolor{mlp_code0}{RGB}{204,201,221}
\definecolor{mlp_code1}{RGB}{102,95,153}
\definecolor{mygray}{HTML}{f0f0f0}

\definecolor{token_blue}{RGB}{84, 120, 140}

\usepackage{float}

\newlength\savewidth\newcommand\shline{\noalign{\global\savewidth\arrayrulewidth \global\arrayrulewidth 1pt}\hline\noalign{\global\arrayrulewidth\savewidth}}
\newcommand{\tablestyle}[2]{\setlength{\tabcolsep}{#1}\renewcommand{\arraystretch}{#2}\centering\footnotesize}

\newcolumntype{x}[1]{>{\centering\arraybackslash}p{#1pt}}
\newcolumntype{y}[1]{>{\raggedright\arraybackslash}p{#1pt}}
\newcolumntype{z}[1]{>{\raggedleft\arraybackslash}p{#1pt}}

\newcommand\hshline{\noalign{\global\savewidth\arrayrulewidth
  \global\arrayrulewidth 0.5pt}\hline\noalign{\global\arrayrulewidth\savewidth}}

\renewcommand{\paragraph}[1]{\vspace{1.25mm}\noindent\textbf{#1}}

\definecolor{green}{HTML}{009000}
\definecolor{red}{HTML}{ea4335}

\newcommand{\method}{\textbf{VividWorld}\xspace}

\newcommand{\livefig}[3]{\IfFileExists{#1}{\includegraphics[width=#2]{#1}}{%
  \fbox{\parbox[c][#3][c]{0.97#2}{\centering\small\color{gray}[figure in progress: \texttt{\detokenize{#1}}]}}}}

\title{\method: Agentic Generation of Explorable and Dynamic 3D Worlds}
\author[1,2,*]{\mbox{Zhengyuan Lin}}
\author[1,2,*]{\mbox{Xiaojie Xu}}
\author[1]{\mbox{Zhen Li}}
\author[3]{\mbox{Yufei Zheng}}
\author[1]{\mbox{Runyi Li}}
\author[1,2]{\mbox{Yonghao Yu}}
\author[3]{\mbox{Gongxuan Wang}}
\author[3]{\mbox{Zian Meng}}
\author[3]{\mbox{Yuanyang Yin}}
\author[2,\dagger,\ddagger]{\mbox{Chuanhao Li}}
\author[2,3,\dagger]{\mbox{Kaipeng Zhang}}
\makeatletter
\gdef\affiliationlist{{\small $^{1}$The University of Tokyo\quad $^{2}$Alaya Lab\quad $^{3}$Shanghai Innovation Institute}}
\makeatother
\abstract{
Generating freely explorable dynamic worlds from text requires long-term spatiotemporal consistency.
Video world models directly synthesize visual observations, making such consistency difficult to maintain during prolonged exploration and repeated revisits.
Explicit 3D representations naturally support consistency across viewpoints and time through persistent geometry and motion, while remaining editable and extensible.
Although spatial layout, asset modeling, and animation traditionally require substantial manual effort, recent advances in large multimodal models enable agents to automate these processes by operating 3D tools and inspecting rendered results.
In this paper, we present \textbf{\method}, a multi-agent framework for constructing freely explorable dynamic 3D worlds from a single text prompt.
A planner agent first conducts subject-specific research and develops a shared world specification encompassing scene composition, navigable regions, visual quality requirements, and dynamic behaviors.
To promote visual completeness throughout the navigable space, the framework allocates modeling detail according to asset visibility from reachable viewpoints.
Guided by this specification and predefined reference designs, builder agents model and animate assets to promote spatial and temporal coherence.
Independent reviewer agents evaluate rendered views, traversal sequences, and motion clips sampled throughout the navigable space, while a supervisor agent oversees the construction process and directs revisions based on their feedback.
The resulting worlds can be freely explored, edited, and extended.
}

\github{\href{https://zylinh.github.io/VividWorld/}{\texttt{https://zylinh.github.io/VividWorld/}}}
\date{December 29, 2026}

\begin{document}
\maketitle
{\renewcommand{\thefootnote}{*}\footnotetext{Equal contribution; \textsuperscript{\(\ddagger\)}Project lead.}}
{\renewcommand{\thefootnote}{\ensuremath{\dagger}}\footnotetext{Corresponding authors: chuanhao.li@shanda.com, kaipeng.zhang@shanda.com}}

\enlargethispage{12pt}
\vspace{10pt}
\noindent\begin{minipage}{\linewidth}
    \centering
    \livefig{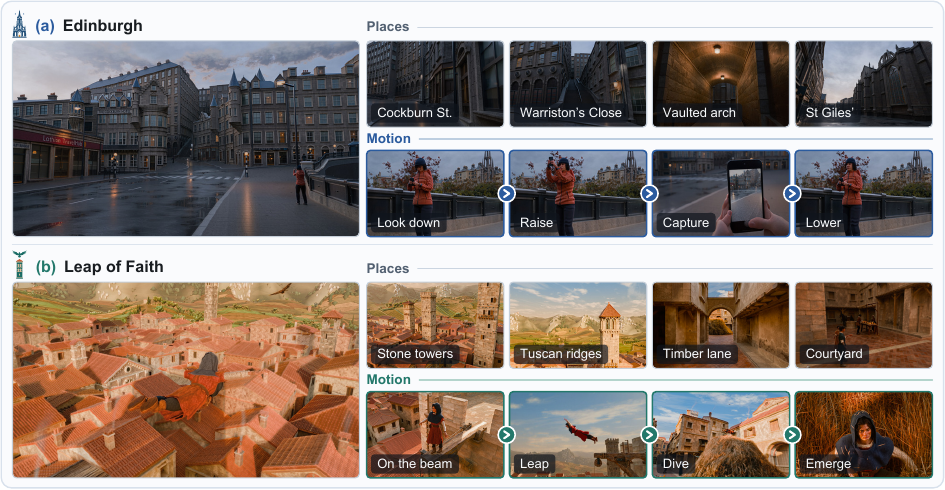}{\linewidth}{8.2cm}
    \captionof{figure}{Overview of worlds built by \method, each from a single text prompt.}
    \label{fig:teaser}
\end{minipage}
\clearpage

\section{Introduction}
\label{sec:intro}

Generating freely explorable and dynamic 3D worlds from natural language descriptions is an important goal of generative AI, with broad applications in gaming, filmmaking, and virtual production.
Beyond content creation, such worlds provide environments for simulation~\cite{deitke2022procthor,virtualcommunity2025} and enable the generation of annotated video sequences with known camera poses, geometry, and motion for training and evaluating world models~\cite{xu2026worldrover}.
A fundamental requirement for free exploration is long-term spatiotemporal consistency, as users may observe the same environment from different viewpoints, revisit previously explored regions, and experience its evolution over time.

Video world models approach this problem by directly synthesizing visual observations conditioned on user interactions~\cite{alayaworld2026,ball2025genie3,hyworld2025}.
Despite advances in incorporating memory, geometric representations, and evolving world states~\cite{alayaworld2026,liveworld2026}, maintaining spatiotemporal consistency during prolonged exploration and repeated revisits remains challenging.
Explicit 3D representations offer a natural alternative by persistently encoding geometry and motion, allowing observations across viewpoints and time to be rendered from the same underlying world while preserving editability and extensibility.
Advances in 3D asset generation~\cite{trellis,hunyuan3d2} and world generation~\cite{hunyuanworld2025,worldgrow2025,worldgen2025} have made explicit 3D content increasingly accessible, with further efforts introducing environmental dynamics, object and character motion, and agent behaviors~\cite{latticeworld2025,worldcraft2025,livingworld2026,gta2026,virtualcommunity2025}.
Nevertheless, constructing a complete dynamic world still requires coordinated spatial layout, asset modeling, animation, and verification, which traditionally involve substantial manual effort and domain expertise.

The growing capabilities of large language and multimodal models offer a promising avenue for automating this labor-intensive process.
Through tool use~\cite{toolformer,react} and feedback-driven refinement~\cite{reflexion}, autonomous agents can perform a range of 3D creation tasks, including scene composition, material editing, and asset animation in Blender~\cite{hu2024scenecraft,blenderalchemy,simworlds,dycraft,artimo}.
These capabilities enable agents to research the target environment, generate scripts for constructing and animating assets, and inspect rendered results for iterative refinement.
Moreover, script-based construction preserves explicit scene components, including objects, materials, rigs, and keyframes, allowing the resulting world to be edited and extended at the component level.

Extending these capabilities to the generation of freely explorable and dynamic 3D worlds introduces two fundamental challenges.
First, how can visual completeness be maintained throughout the navigable space?
A scene that appears visually convincing from a set of predefined viewpoints may expose incomplete geometry, insufficient detail, or inconsistent spatial arrangements as users explore it from different positions and orientations.
Free exploration therefore requires modeling and evaluation to account for the full range of observations accessible to users.
Second, how can dynamic behaviors be coherently integrated into the surrounding environment?
The plausibility of motion depends on both the semantic context and the spatial structure of the environment.
For instance, the movement of people and animals must be compatible with the surrounding geometry, while interactions between moving elements require appropriate timing and spatial contact.
These dependencies call for coordinated planning of spatial structure and temporal dynamics throughout world construction.

\begin{figure*}[t]
    \centering
    \livefig{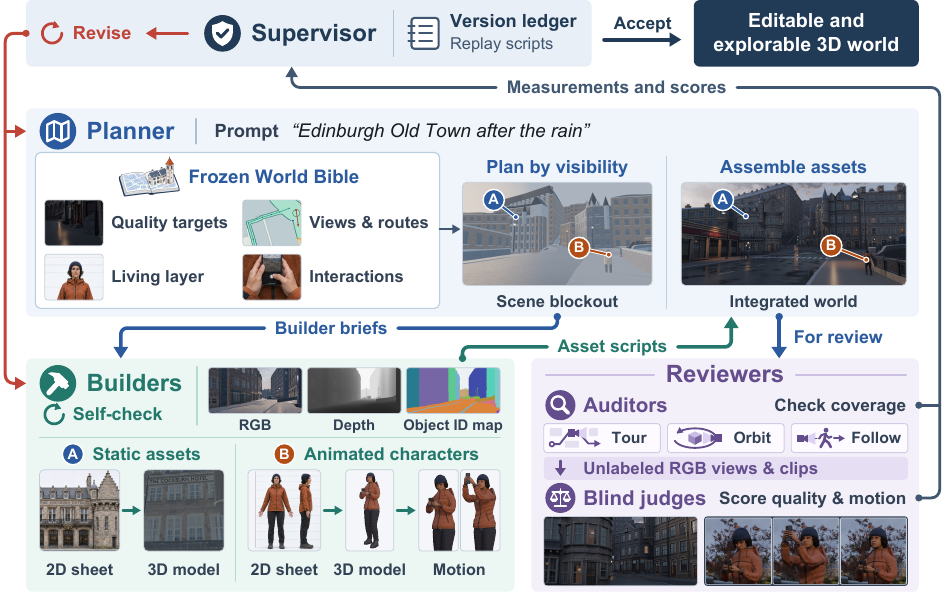}{\linewidth}{10.02cm}\vspace{4pt}
    \caption{The multi-agent framework of \method. Planner, builder, and reviewer agents coordinate through a shared World Bible, while the supervisor oversees each stage and directs revisions.}
    \label{fig:overview}
\end{figure*}

In this paper, we present \textbf{\method}, a multi-agent framework for generating freely explorable and dynamic 3D worlds from a single text prompt (Fig.~\ref{fig:teaser}).
Our framework coordinates planning, construction, evaluation, and revision through a shared world specification, with the navigable space and temporal dynamics jointly informing these stages (Fig.~\ref{fig:overview}).
Since a short text prompt typically underspecifies the details required to construct a complete world, a planner agent first conducts subject-specific research and translates the input into a structured specification, termed the \emph{World Bible}.
Inspired by the series bibles used in film and game production, the World Bible defines scene composition, navigable regions, visual quality requirements, and dynamic behaviors.
Based on this specification, the planner allocates modeling detail according to asset visibility from reachable viewpoints, coordinates spatial and temporal relationships among moving elements, and decomposes the construction process into individual tasks for builder agents.

Builder agents construct and animate assets in parallel.
Each asset is initially defined by a fixed design sheet generated using an image generation model, with layered references derived from the same sheet to maintain geometric and visual consistency across iterations.
Independent reviewer agents sample and score rendered views, walkthroughs, and motion clips across the reachable space under blind evaluation, without knowing which agents constructed the assets or which views were composed.
A supervisor agent oversees the entire process, communicates each finding to the responsible agent for revision, and records each version as replayable scripts.
The framework relies exclusively on inference-time reasoning and tool use, without task-specific training.

Starting from a single text prompt, \method constructs dynamic 3D worlds that support free exploration while preserving the editability and extensibility of their underlying representations.
The explicit geometry and motion also enable annotated rendering, offering potential applications in simulation and world model development.
Our main contributions are summarized as follows:
\begin{itemize}
    \item \textbf{An agentic framework for explorable and dynamic 3D world generation.} We present \method, a multi-agent framework that transforms a single text prompt into an explicit, dynamic, and editable 3D world through inference-time reasoning and tool use, without task-specific training.
    \item \textbf{Coordinated spatial planning and dynamic construction.} We introduce a shared World Bible coordinating visibility-aware detail allocation, asset construction, and motion design across agents, promoting visual completeness throughout navigable space and coherent dynamics within the environment.
    \item \textbf{Closed-loop evaluation and refinement for free exploration.} We develop a multi-agent review mechanism that combines independent assessments of rendered views, traversal sequences, and motion clips across the navigable space with supervisor-directed revisions to improve spatial and temporal coherence.
\end{itemize}
\section{\method}
\label{sec:method}

\subsection{Overview}
\label{sec:method_overview}

\method constructs an explorable and dynamic 3D world from a single text prompt through four kinds of agents (Fig.~\ref{fig:overview}).
The planner expands the prompt into a shared world specification, the World Bible, allocates modeling detail by visibility, and prepares a brief for each builder.
Builders then create static and animated assets from 2D design sheets, and the planner assembles them into one world with shared coordinates and timing.
Reviewers sample the navigable space and assess the world independently, and the supervisor directs revisions based on their findings and records each version.

Given a text prompt $p$, \method constructs a world
\begin{equation}
  \mathcal W=\bigl(\mathcal O,\ \mathcal A,\ \mathcal L\bigr),
\end{equation}
where $\mathcal O=\{O_k\}$ is the set of static objects, $\mathcal A=\{A_j\}$ is the set of elements animated over a loop of duration $T$, and $\mathcal L$ is a \emph{ledger} recording the scripts and dependencies of each version.
Every element is constructed by a Blender script, producing editable geometry and materials, with rigs and keyframes for animated elements.

Users explore this world through renderings $\operatorname{R}(\mathcal W,c,t)$ at times $t\in[0,T)$ from cameras that include designated \emph{anchor views} (key establishing compositions) and cameras for walking, orbiting, and following an actor.
Because a follow camera moves with its actor, the available cameras $\mathcal C(t)$ depend on time, and the navigable space over time is the set of reachable camera and time pairs
\begin{equation}
  \Omega=\{(c,t)\mid 0\leq t<T,\ c\in\mathcal C(t)\}.
\end{equation}
Since users may view the world from any of these places at any moment, visual completeness is required over the whole of $\Omega$, not only at the anchor views, and the dynamics should be coherent with the surrounding environment.

A text prompt fixes neither $\Omega$ nor what a good result would be for its subject, so \method decides both in writing before anything is built.
The planner analyzes the prompt into a \emph{World Bible}
\begin{equation}
  \mathcal B=\bigl(\mathcal Q,\ \mathcal E,\ \Lambda,\ \mathcal I\bigr),
\end{equation}
in which $\mathcal Q$ states the visual quality requirements, $\mathcal E$ the scene composition and navigable regions, given as views and routes from which $\Omega$ follows, and $\Lambda$ and $\mathcal I$ the dynamic behaviors, namely the \emph{living layer} of actors and environmental effects and the interactions among them.
Once reviewed, $\mathcal B$ is frozen and every later step works against it: planning allocates modeling detail over $\Omega$, builders work toward $\mathcal Q$, and the review samples $\Omega$.

These steps are divided among agents with separate roles, so that no agent approves its own work (Table~\ref{tab:roles}).
A single supervisor directs the run and leaves construction to the planner and the builders, who work on their own assets in parallel.
Reviewers take no part in construction and are of two types. \emph{Auditors} measure the scene and render sampled views and clips, and \emph{blind~judges} score these samples in shuffled order, with builder identities and view labels withheld.
Agents exchange work through saved files, such as plans, scripts, and review packets, so the supervisor can trace a problem to the step that produced it.

\begin{table}[t]
\tablestyle{4pt}{1.22}
\begin{tabular*}{\linewidth}{@{\extracolsep{\fill}}y{87}y{115}y{118}y{95}@{}}
\shline
\textbf{Role} & \textbf{Responsibilities} & \textbf{Outputs} & \textbf{Constraints} \\
\hline
Supervisor & Coordinate all stages and verify results & Revision briefs, acceptance decisions, version ledger & Cannot build or edit the scene \\
Planner & Plan the world and integrate assets & World Bible, plan, briefs, integrated world & Cannot approve its own work \\
Builders & Model, rig, and animate assigned assets & Design sheets, asset and motion scripts & Own assets only \\
Reviewer (Auditor) & Render samples and run scene checks & Shuffled review packets, measurements & Read-only scene access \\
Reviewer (Blind Judge) & Score visual quality and motion & Scores and itemized findings & No builder identities or view labels \\
\shline
\end{tabular*}
\caption{Agent roles in \method, with the responsibilities, outputs, and constraints of each.}
\label{tab:roles}
\end{table}

\subsection{Supervisor Agent}
\label{sec:method_ledger}

\paragraph{Oversight and revision.}
The supervisor approves the World Bible, the plan, and each brief before work begins.
It checks that each decision is supported by the research and that the chosen interpretation is one a viewer would recognize. When another interpretation recorded by the planner fits the prompt better, the supervisor can ask for it instead.
When a result is delivered, it reruns the agents' own checks and weighs them with the auditors' measurements and the judges' scores to accept the version or request changes.
Each request goes to the step where the problem arose. A missing surface returns to its builder, while a timing error shared by several actors returns to the planner.
Every request states the finding with its evidence, the target to reach, and the parts that already pass and should be kept, so that a repair does not undo earlier work.
Revision continues until a version meets its criteria. If repeated rounds bring no further improvement, the supervisor keeps the best version so far as \emph{best effort}, notes its open issues, and moves on.

\paragraph{Version ledger.}
The supervisor records each version in a ledger with its parent, input, scripts, and dependencies, after replaying the build and matching it against the reviewed version.
Edits and extensions become child versions (Sec.~\ref{sec:applications}), so any recorded version can be rebuilt or developed further.

\subsection{Planner Agent}
\label{sec:method_planner}

\subsubsection{From a Prompt to a World Bible}
\label{sec:method_analysis}

\begin{figure*}[t]
    \centering
    \livefig{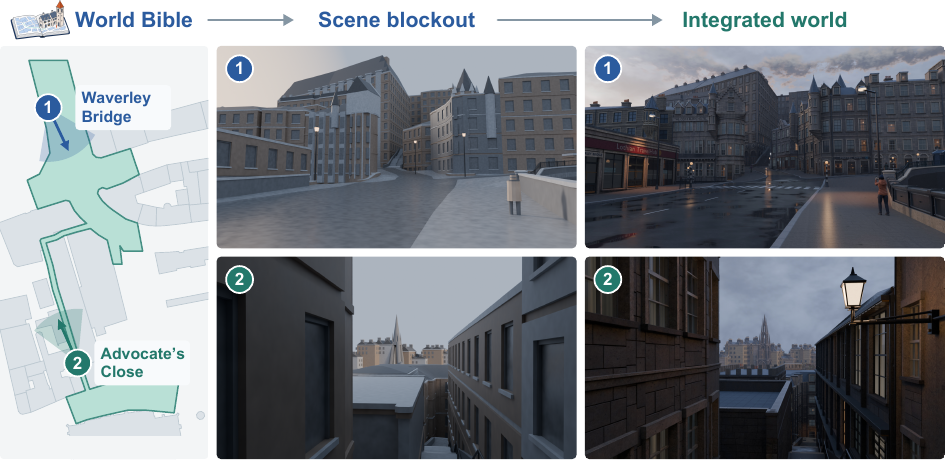}{.95\linewidth}{7.8cm}
    \caption{From the World Bible to the integrated world in Edinburgh. The blockout turns the plan into a coarse layout, and each finished view uses the same camera.}
    \label{fig:bible_blockout}
\end{figure*}

\paragraph{Analysis and research.}
A short prompt leaves most of the world open.
The planner first expands it into a task statement covering what the world shows, where it begins, how it is explored, and what matters most, with the wording of the prompt taking precedence.
It then searches the web on its own for sources such as maps, survey data, and photographs, asking what distinguishes the subject from others of its kind, how its space is laid out, what moves there, and what makes it read as real (Fig.~\ref{fig:overview}).
Where the prompt allows several interpretations, it compares them, selects one, and records the reason.
Each finding is kept with its source and the design decision it supports, so that later agents can see why a choice was made.

\paragraph{Quality targets.}
From this analysis, the planner writes $\mathcal Q$, which sets out what professional work on this subject would look like.
It names a reference production tier, such as a game cinematic or an architectural visualization, with a few public examples, and states what makes the subject compelling, from its motion and timing to its light and materials.
A few ranked priorities then become targets that can be checked in a render, such as proportions, timings, contact windows, or material values.
The targets are scaled by coverage tier (Sec.~\ref{sec:method_planning}), so that the anchor views carry the full reference and distant scenery requires only a consistent silhouette, color, and light.

\paragraph{Views and routes, living layer, and interactions.}
For exploration, $\mathcal E$ sets the \emph{play volume} $V$, the navigable region in which the camera may move, together with the camera modes, anchor views, and main routes.
Each edge of $V$ either ends at a feature of the scene or is left open as a \emph{frontier} for later extension.
The living layer $\Lambda$ is designed together with the place, since what moves is much of what makes a world read as natural.
Each entry states why the element is there and where and when it acts, and each interaction $\iota\in\mathcal I$ names its participants, which of them leads and which reacts, a time window $[a_\iota,b_\iota]\subset[0,T)$, and any contacts.
An interaction can be as light as one character looking at another.
The planner also records what it leaves out and why, since not every place needs a crowd, an animal, or a vehicle.

The Edinburgh prompt starts on Waverley Bridge.
From a map of the area~\cite{openstreetmap}, the planner works out what users see from the bridge and where they can look back toward the Scott Monument later in the walk (Fig.~\ref{fig:bible_blockout}).
Once the supervisor approves the Bible, it is frozen and later changes are recorded as amendments, so that the scope of the world stays fixed while it is built.

\subsubsection{Planning and Integration}
\label{sec:method_planning}

\paragraph{Visibility-aware detail allocation.}
To promote visual completeness throughout the navigable space, the planner allocates modeling detail according to what users can see.
A visibility probe tests lines of sight from a finite set $\mathcal C_{\mathrm{probe}}$ of eye-level, orbit, and anchor cameras, and records for each object $o$ its largest and its mean screen share,
\begin{equation}
  v_{\max}(o)=\max_{c\in\mathcal C_{\mathrm{probe}}}\operatorname{share}(o,c),
  \qquad
  v_{\mathrm{mean}}(o)=\operatorname*{mean}_{c\in\mathcal C_{\mathrm{probe}}}\operatorname{share}(o,c),
\end{equation}
since a doorway may fill the frame briefly while a distant tower appears in many views.
Objects are assigned coverage tiers, from the primary tier \emph{T0} for the main action and the anchor views, through the secondary tier \emph{T1} for other surfaces seen during exploration, to \emph{T2} for distant scenery, and what no point of the play volume can see is not built.
The tiers set both the detail an asset receives and the targets of $\mathcal Q$ that apply to it.
Before any detail, a coarse \emph{blockout} of the whole play volume is built and checked for gaps. It also settles the scale, the routes, and the main sight lines that later assets follow.
All builders start from the same blockout and replace it part by part until the world is complete (Fig.~\ref{fig:bible_blockout}).

\paragraph{Plan and briefs.}
For each asset, the plan chooses how it will be made, from add-ons, libraries, and open assets to the builder's own code.
The planner also prepares the measurement tools and validates them on known cases, including planted defects that each check has to catch.
Each builder then receives a brief with references, targets, spatial constraints, and points of contact with other assets.

\paragraph{Integration in space and time.}
\label{sec:method_living}
The planner turns the living layer and the interactions into shared coordinates and time windows, so that elements built separately meet at the same place and moment. Clearances between moving elements are set at this stage, so that collisions are avoided in the plan rather than found in review.
\label{sec:method_integrate}
When the assets arrive, it places them through the parameters their scripts expose, assembles the world with a Blender script, and checks walkable connections and interactions before review.

\subsection{Builder Agents}
\label{sec:method_build}

\begin{figure*}[t]
    \centering
    \livefig{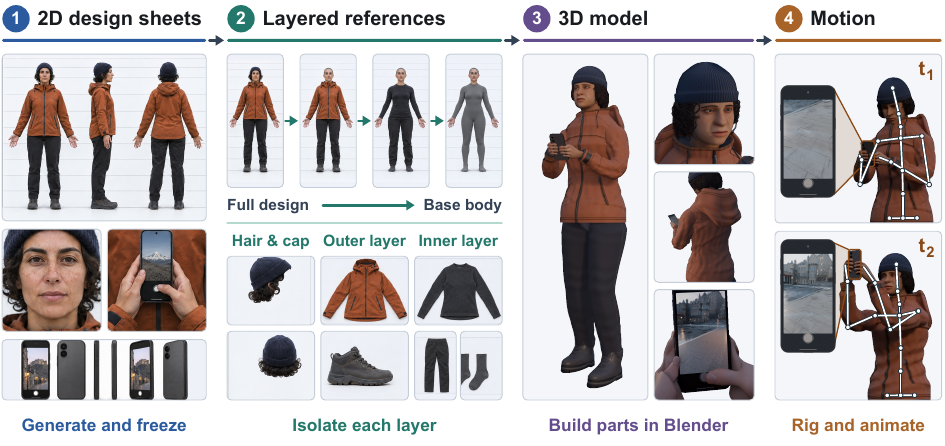}{.95\linewidth}{7.55cm}\vspace{6pt}
    \caption{Image-guided construction, shown for an actor. Layered references guide modeling, assembly, and rigging.}
    \label{fig:layers}
\end{figure*}

Each builder owns one asset or a group of related assets, such as a zone, a character or a creature, and works from its brief in parallel with the others.

\paragraph{Image-guided construction.}
Before modeling an asset, the builder uses its brief and references to generate a multi-view design sheet with an image generation model (Fig.~\ref{fig:layers}).
It checks proportions and landmarks across views, corrects inconsistencies by editing the sheet, and freezes the approved design.
For layered assets such as characters, the builder then creates edited versions of the frozen sheet that remove one layer at a time, from the outermost layer to the base body, while preserving pose and scale.
These layered references show each part on its own, together with the surfaces it covers in the full design.
The builder models each layer as a separate part in modular Blender Python scripts, compares its rendered silhouette with the reference views (Sec.~\ref{sec:method_impl}), and binds the assembled parts to a shared rig.
Static scenery is modeled to its coverage tier. Visible detail such as openings, cornices, and railings is built as geometry, surfaces that can be seen from behind are finished as well, and sizes follow the scale references in the World Bible.
Some materials are programmed procedurally in Blender, and others use tileable textures generated by an image generation model or taken from licensed sources.

\paragraph{Animation and iteration.}
Builders write the rigs and keyframes in the same scripts and animate their assets on the planned timeline (Fig.~\ref{fig:layers}).
The rig is chosen to suit the body and its motion, such as a biped for people or folding wings for birds.
They check each motion by its type, such as foot contact for walkers and grip for characters that handle objects.
Interactions between actors, objects, and the scene are animated on the same timeline, such as an actor raising a phone while its screen follows the view. Secondary parts such as cloth and feathers follow the main motion with a slight delay. At the end of the loop, pose, position, and velocity return to those of the first frame, so that the world repeats without a visible cut.
In each round, they compare the renders with the design sheet and the motion with the plan, and fix the largest mismatch first (Fig.~\ref{fig:overview}).
Builders also choose extra views where a failure could hide, and add a new one whenever a problem escapes the existing set.
The process repeats until the targets are met or the round limit is reached.

\subsection{Reviewer Agents}
\label{sec:method_verify}

Reviewers work in fresh sessions.
Auditors render sampled views and clips and run measured checks, using depth and object IDs to find coverage gaps and flicker.
Blind judges receive only RGB views and clips, shuffled and without builder names or view labels, and each is instructed to read only its own packet.

\begin{figure*}[t]
    \centering
    \livefig{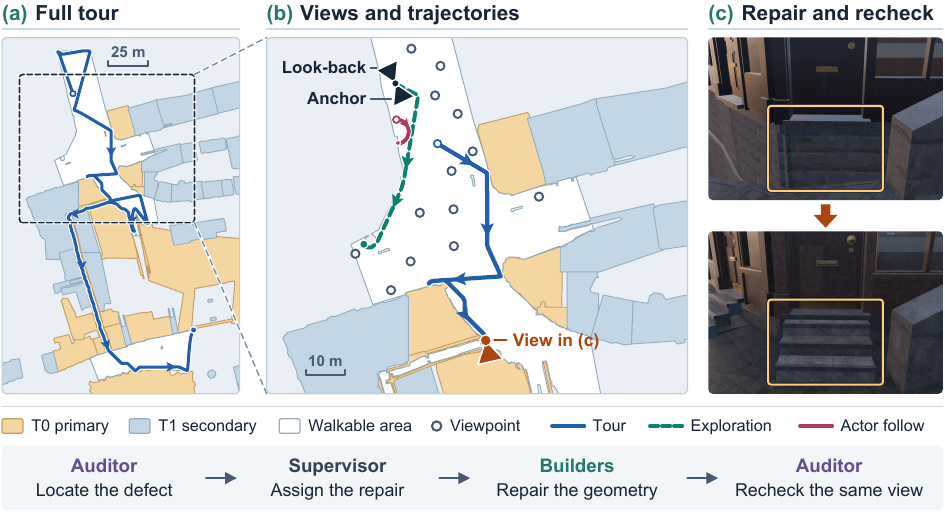}{\linewidth}{8.7cm}
    \caption{From review to repair. (a)~The full tour, with buildings colored by coverage tier (Sec.~\ref{sec:method_planning}). (b)~Sampled viewpoints and camera trajectories in the dashed region of (a). (c)~Steps before and after repair, seen from the orange marker in (b). The bottom row shows how a defect passes between agents.}
    \label{fig:verify}
\end{figure*}

\paragraph{Sampling for review.}
\label{sec:gap_obs}
To catch defects beyond the anchor views and during motion, auditors sample camera poses and times $S\subset\Omega$ throughout the navigable space by script (Fig.~\ref{fig:verify}a,b).
Among the traversal sequences, or walkthroughs, tours visit the points of interest, while exploratory walks seek out places not yet seen. Look-backs reverse the heading at each anchor, and follow shots track moving actors.
Other samples include orbits, close-ups, panoramas, and boundary views.
Random viewpoints and exploratory walks use a fresh seed, so builders know what kinds of view will be reviewed but not which.

\begin{table}[!t]
\tablestyle{5pt}{1.24}
\begin{tabular}{y{78}y{148}y{66}y{120}}
\shline
\textbf{Criterion} & \textbf{Definition} & \textbf{Evidence} & \textbf{Target} \\
\hline
\rowcolor{rowgray}\multicolumn{4}{l}{\textit{Auditors}} \\
Objects & Multi-angle consistency and close-up defect severity & Orbit views & No blocker or major defect \\
Geometry \& physics & Contact violations, back faces, coverage gaps, foot sliding, flicker, and loop wrap drift & Fixed views and all frames & 0 contact violations, backface ratio $\leq 0.20\,\%$, coverage gaps $\leq 8.0\,\%$, foot sliding $\leq 30$\,mm, flicker $\leq 0.04$, loop wrap drift $\leq 10$\,mm \\
\hshline
\rowcolor{rowgray}\multicolumn{4}{l}{\textit{Blind judges}} \\
View scores & Mean $\bar q_S$ and lowest-quarter mean $q_{25}$ over sampled views & Sampled views & $\bar q_S\geq 0.70$, $q_{25}\geq 0.60$ \\
Viewpoint gap $\Delta$ & Anchor mean minus sampled mean & Anchor and sampled views & $\Delta\leq 0.15$ \\
Walkthroughs & Lowest-quarter score over route segments & Walkthroughs & $\geq 0.60$ per route \\
Motion & Blind rating of each animated element and interaction over the loop & Motion clips & Mean $\geq 0.80$, no item at 0 \\
Regression & Blind pairwise comparison against the last accepted version & Both versions & No regression \\
\shline
\end{tabular}
\caption{Review criteria and acceptance targets. Criteria are grouped by agent, and all targets are fixed before a run.}
\label{tab:measures}
\end{table}

\paragraph{Scores and acceptance.}
Auditors inspect objects up close and run measured checks on geometry and motion, such as coverage gaps, contact violations, foot sliding, flicker, and loop continuity.
Object defects are rated by the distance at which users could notice them. Judges then score the rendered views and clips. For each view, they consider whether surfaces read as real geometry, whether the scene is complete, how materials look at that distance, and whether the view matches the intended look. For motion, they consider silhouette, naturalness, deformation, and contact, and for interactions, whether the participants read as part of one event.
Let $q(c,t)\in[0,1]$ be a judge's score for the rendering $\operatorname{R}(\mathcal W,c,t)$, $\bar q_X$ its mean over a view set $X$, and $K$ the designated anchor views. The look of a world over $S$ is summarized by
\begin{equation}
  \bar q_X=\operatorname*{mean}_{(c,t)\in X}q(c,t),\qquad
  q_{25}=\bar q_{S_{25}},\qquad
  \Delta=\bar q_K-\bar q_S,
\end{equation}
where $S_{25}$ is the lowest-scoring quarter of $S$.
The lowest-quarter mean $q_{25}$ exposes weak regions that barely move the mean, and the \emph{viewpoint gap} $\Delta$ measures whether quality is concentrated in the anchor views rather than distributed across the navigable space. Since a small $\Delta$ can coexist with low means, the quantities are read together.
The same aggregation applies to walkthrough segments, which are short enough that a weak stretch is not hidden by a strong average.
A version is accepted when every criterion in Table~\ref{tab:measures} reaches its target, fixed before the run, and a blind pairwise comparison finds no regression against the last accepted version.

\paragraph{From review to revision.}
Each defect is reported with the image or clip that shows it, so the supervisor can send a concrete repair target to the responsible agent (Sec.~\ref{sec:method_ledger}).
After the repair is integrated, an auditor rechecks the same viewpoint to confirm that the problem is resolved, which closes the loop between evaluation and refinement, as with the repaired steps in Fig.~\ref{fig:verify}c.

\subsection{Implementation}
\label{sec:method_impl}
\begin{figure*}[!p]
    \centering
    \livefig{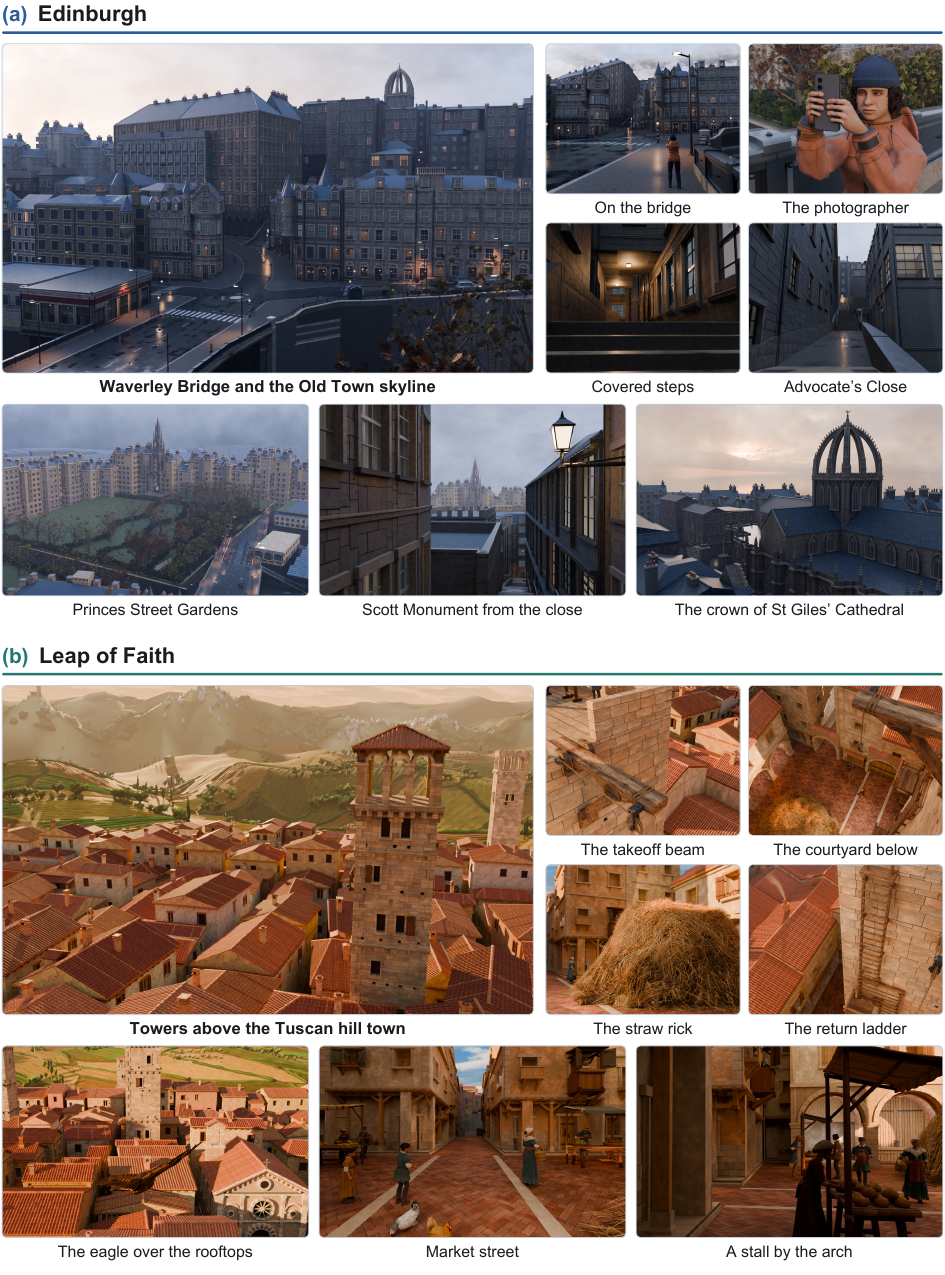}{\linewidth}{20cm}
    \caption{Worlds built by \method. Each world is shown from different viewpoints.}
    \label{fig:gallery}
\end{figure*}

\paragraph{Models.}
The supervisor and the judges run on Claude Opus~5.5~\cite{claudeopus55}, the planner and the builders run on GPT-6.3~Astra~\cite{gpt6astra} through Codex, and auditors run on either model.
All agents work at high reasoning effort by default, which the supervisor can adjust for each task.
They follow written instructions at inference time, without task-specific training (Appendix~\ref{sec:app_prompts}).

\paragraph{Tools and rendering.}
The agents use web search and Blender~5.2.6~LTS, and can install further add-ons and resources found in their research.
The planner and the builders use GPT Image~2.6~\cite{gptimage} through Codex to generate and edit design sheets, layered references, and tileable textures.
Final views are rendered with Cycles path tracing.

\paragraph{Revision settings.}
In addition to the world-level targets in Table~\ref{tab:measures}, builders compare the silhouette of each part with its design sheet, with a target IoU of $0.85$ in each main view and $0.75$ for small parts.
A brief allows up to six rounds, and revision stops earlier when two consecutive rounds change the score by less than $0.03$.

\section{Results}
\label{sec:worlds}

\subsection{Built Worlds}
\label{sec:worlds_built}
\begin{figure*}[t]
    \centering
    \livefig{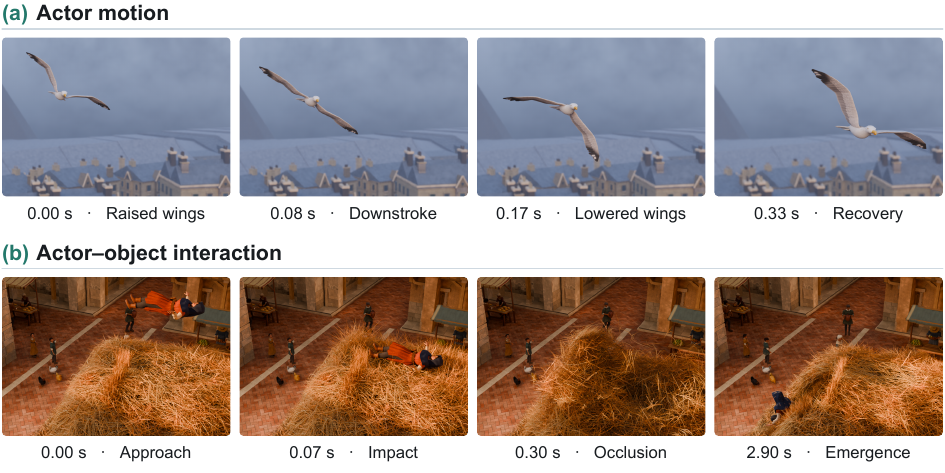}{\linewidth}{6.8cm}
    \caption{Motion and interaction over time. (a)~A gull beats its wings. (b)~An actor dives into the straw and emerges.}
    \label{fig:dynamics}
\end{figure*}

Figure~\ref{fig:gallery} shows worlds built by \method.
Each world can be replayed in Blender or explored interactively (Fig.~\ref{fig:applications}a).
Both contain moving elements as well as interactions between them, and elements that interact are built separately on a shared timeline.
Figure~\ref{fig:dynamics} gives an example of each, a gull in flight and an actor diving into straw that parts and closes around her.
All views are rendered in Cycles.
The two prompts leave different amounts open. The first names a real place and a starting point, while the second gives only an idea, so more of its design comes from the planner.

\paragraph{Edinburgh.}
The prompt asked for ``an explorable 4D reconstruction of Edinburgh Old Town after the rain, starting from Waverley Bridge.''
The planner considered three readings of this request, a quiet climb at dawn, a shorter climb by the stairs, and a busy evening along the shopping street. It chose the first, which keeps the view back to the Scott Monument and leaves room for one continuous route.
Through its own web search, the planner found surveyed elevations~\cite{scotlidar5} and mapped footprints on OpenStreetMap~\cite{openstreetmap}, and used them to lay out the route from Waverley Bridge through Advocate's Close to High Street (Fig.~\ref{fig:gallery}a). It also matched facades to building records and dated photographs.
Near the top, users can look back toward the New Town before reaching St Giles' Cathedral.
The route crosses the railway valley, passes covered steps and narrow closes, and comes out 28\,m higher, so that the same buildings are seen from several levels. Facades from different periods keep their own stonework, openings, and signs, and wet paving reflects the street lamps.
Seventeen animated elements share a 16\,s loop.
Clouds drift over the ridge, raindrops splash into puddles, and a herring gull flies above the rooftops. On the bridge, a traveler raises her phone, takes a photo, and lowers it again.

\paragraph{Leap of Faith.}
The prompt ``a 4d segment about the leap of faith'' names an archetype rather than a place, and the planner set it in a hill town in fourteenth-century Tuscany (Fig.~\ref{fig:gallery}b).
Of the readings considered, a dive from a rooftop into straw was kept, as it is the image most people connect with the phrase. The surroundings were then designed to explain the act, with a grain tower, a loading beam, and a harvest store that make the straw and the height part of daily life.
Thirty-five animated elements share a 60\,s loop.
Residents and a market mule move through the courtyard and an eagle circles overhead. An actor walks out along a beam, looks across the roofs, and leaps. She spreads her arms, rolls in the air, and lands on her back in the straw, which opens under her weight and closes again before she climbs out. She then returns up the outer wall of the tower, so the loop ends where it began. The courtyard, market street, roofs, and hills continue around her, and the leap can be watched from the ground, from the beam, or from above the roofs.

\begin{figure*}[t]
\centering
\livefig{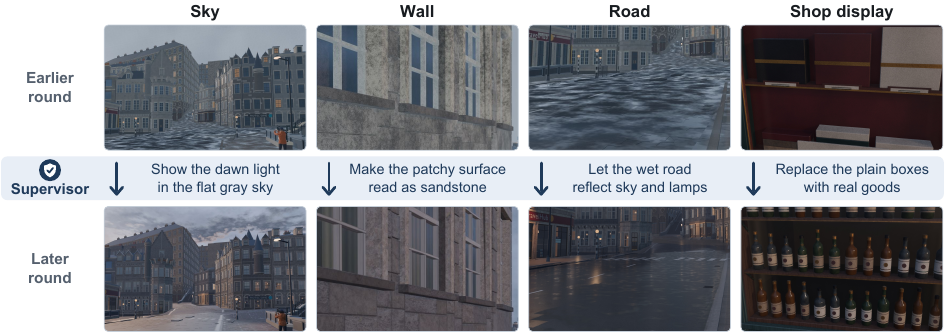}{\linewidth}{3.8cm}
\caption{Examples of iterative revision. Each column shows a supervisor request and the resulting change in Edinburgh.}
\label{fig:revision}
\end{figure*}

\subsection{Iterative Revision}
\label{sec:worlds_revision}

Each world is refined through repeated rounds of review and revision.
Figure~\ref{fig:revision} shows four examples from Edinburgh, each with the supervisor's request between two intermediate rounds.
The requests come from what reviewers see in the renders. A flat gray sky gains clouds and the light of dawn, patchy walls become coursed sandstone, a road that looked frozen turns into wet asphalt that reflects the lamps, and plain boxes on a shop display give way to real goods.
Each request names what should change, so the result can be checked from the same camera.
When recent versions are compared under the same conditions, judges prefer the newer one in most views, and the gains become smaller as the remaining issues grow more local.

Across both worlds, revision also removes the contact violations found in earlier versions.
Table~\ref{tab:revision} reports the scale, measured checks, and blind review scores for both worlds.
The viewpoint gap stays within its target in both worlds, so quality is not concentrated in the anchor views.
These scores mainly serve to guide revision. Some have not reached their targets, but both worlds look coherent overall, and they are kept as \emph{best effort} once further rounds bring little improvement (Sec.~\ref{sec:method_ledger}).

\begin{table}[t]
\tablestyle{6pt}{1.18}
\begin{tabular}{y{168}z{86}z{86}z{66}}
\shline
\textbf{Metric} & \textbf{Edinburgh} & \textbf{\emph{Leap of Faith}} & \textbf{Target} \\
\hline
\rowcolor{rowgray}\multicolumn{4}{l}{\textit{Spatial scale and dynamics}} \\
Play volume (W $\times$ L $\times$ H) & 87 $\times$ 207 $\times$ 28\,m & 50 $\times$ 50 $\times$ 31\,m & -- \\
Walkable ground area & 4{,}402\,m$^2$ & 382\,m$^2$ & -- \\
Loop duration $T$ & 16\,s @ 24\,fps & 60\,s @ 30\,fps & -- \\
Animated elements & 17 & 35 & -- \\
\hshline
\rowcolor{rowgray}\multicolumn{4}{l}{\textit{Auditors}} \\
Contact violations & 0 & 0 & 0 \\
Peak backface ratio & 0.09\,\% & 0.02\,\% & $\leq 0.20\,\%$ \\
Loop wrap drift & 0.02\,mm & 0\,mm & $\leq 10$\,mm \\
\hshline
\rowcolor{rowgray}\multicolumn{4}{l}{\textit{Blind judges}} \\
Sampled-view mean $\bar q_S$ & 0.539 & 0.616 & $\geq 0.70$ \\
Lowest-quarter mean $q_{25}$ & 0.440 & 0.554 & $\geq 0.60$ \\
Viewpoint gap $\Delta$ & 0.071 & 0.012 & $\leq 0.15$ \\
Motion mean & 0.524 & 0.566 & $\geq 0.80$ \\
\shline
\end{tabular}
\caption{Results under selected criteria of Table~\ref{tab:measures}. Dashes indicate no target.
Blind scores come from the last full review.
For \emph{Leap of Faith}, they cover ground views, and the backface ratio excludes three impact frames in the straw (0.222\,\%).}
\label{tab:revision}
\end{table}

\begingroup\clubpenalty=10000
\subsection{World Comparison}
\label{sec:worlds_comparison}
\begin{figure*}[t]
    \centering
    \livefig{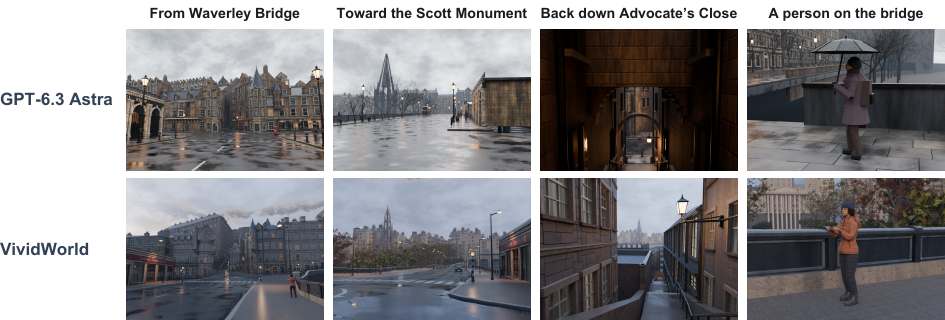}{\linewidth}{5.42cm}
    \caption{Two Edinburgh scenes built from the same demand.}
    \label{fig:direct}
\end{figure*}

For comparison, we give GPT-6.3~Astra a prompt with the same Edinburgh demand and the same tools, including Blender and web search, and it builds the world directly in a single session with persistent mode (Appendix~\ref{sec:app_direct}).
Figure~\ref{fig:direct} pairs views by location.
With \method, the scene becomes a dynamic and lifelike world that users can walk through.
A continuous route climbs from the bridge to High Street, and people, birds, and weather move together over a shared 16\,s loop, bringing the place to life.
The whole navigable space is planned and reviewed, including what lies behind the user and along the side streets.
The street keeps its depth as the camera turns, since facades, roofs, and terrain are built for every direction.
\par
\endgroup

\section{Applications}
\label{sec:applications}

\begin{figure*}[t]
    \centering
    \livefig{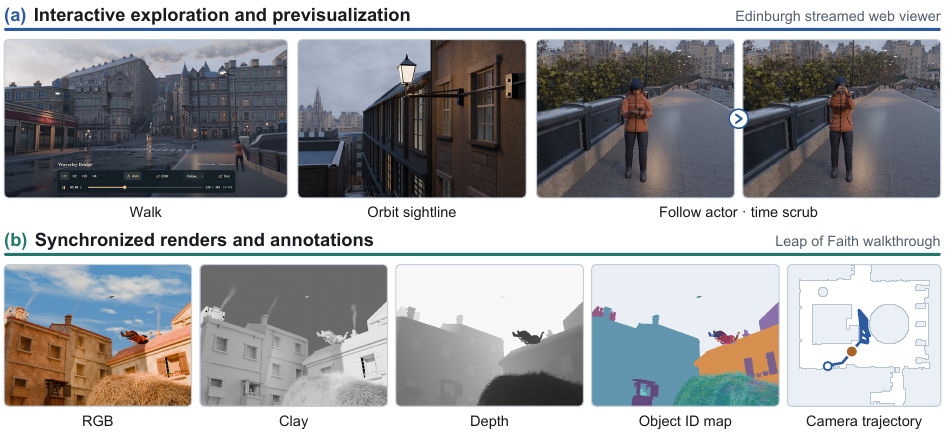}{\linewidth}{6.8cm}
    \caption{Applications.
    (a)~Interactive exploration. (b)~Synchronized renders and annotations of one frame, with the orange point marking the camera position on its trajectory.}
    \label{fig:applications}
\end{figure*}

A world built by \method is an explicit, animated Blender scene kept as modular scripts rather than a fixed video, so it can be explored, rendered, and edited for different uses (Fig.~\ref{fig:applications}).

\paragraph{Interactive exploration and export.}
Each world can be exported through common formats such as glTF and USD to game engines, virtual reality, and the web.
Users can then walk freely, orbit a landmark, follow a moving actor, or scrub through time, for purposes such as game prototyping, virtual visits, and previsualization.
Figure~\ref{fig:applications}a shows one example that runs in a browser.
Since the exported scene shares its layout and cameras with the Blender project, a view chosen during exploration can be rendered again in Blender at higher quality.

\paragraph{Annotated data for world models.}
Geometry, motion, and cameras are all known, so each rendered frame can come with annotations such as depth, object IDs, and camera poses without manual labeling (Fig.~\ref{fig:applications}b).
The same motion can also be replayed along different camera paths or under different lighting.
Such controlled sequences could support the training and evaluation of video world models.

\paragraph{Embodied simulation.}
With explicit geometry, walkable areas, and people and animals moving on a known timeline, the worlds could also serve as environments for embodied agents.
An agent could navigate a street, avoid moving actors, or follow a person, with exact positions available at every moment.
Since the same loop can be replayed, different agents could be tested under the same conditions.

\paragraph{Image-guided world generation.}
The framework can also start from a reference image, such as a photograph or concept art, in place of or together with a short prompt.
The image sets the initial view and the overall look, and the agents rebuild what it shows as editable geometry.
They then plan the areas outside the frame in the same style and add motion, so that a single image becomes a world that users can walk through.

\paragraph{Editing and extension.}
Every object, rig, and material remains separate, so a follow-up prompt can replace one asset, vary a motion path, or change the lighting while the rest of the world stays the same.
New areas can be attached at the open frontiers, so a world can grow step by step into a larger one, with each step recorded as a new version.

\section{Related Work}
\label{sec:related}

\paragraph{Interactive world models.}
World models learn to simulate an environment, and video world models generate observations directly from text, images, actions, or camera controls~\cite{ball2025genie3,ha2018recurrent,parker2024genie,hyworld2025,valevski2025diffusion,yume2025,alayaevoke2026,alayavista2026}, with memory and explicit state representations supporting exploration over longer trajectories~\cite{alayaworld2026,liveworld2026,xiao2025worldmem}.
Some recent methods keep the world state in code and render frames from it with a video model~\cite{chen2026codeasmemory,chen2026codeworldmodel,huang2026programmable}, while others introduce executable rules to govern state transitions in interactive worlds~\cite{worldruler2026}.
Procedural methods construct game levels, terrain, and natural environments from rules, search, and code~\cite{raistrick2023infinigen,shaker2016pcg}.
In 3D, learned generators produce explorable worlds as layered meshes, navigable Gaussian scenes, traversable game environments, and scenes extended one region at a time~\cite{hunyuanworld2025,worldgrow2025,hyworld22026,worldgen2025,yu2025wonderworld}, drawing on 3D asset generation and scene composition~\cite{wang2025embodiedgen,xia2026sage,trellis,hunyuan3d2}.
In 4D, worlds gain motion through environmental effects, camera and object trajectories, scene-guided characters, and dynamic agents and communities~\cite{latticeworld2025,worldcraft2025,livingworld2026,gta2026,virtualcommunity2025}.
Large-scale video datasets provide diverse visual observations and spatial annotations for world modeling, spanning first-person and panoramic videos~\cite{sekai2025,spatialvid2025,wallingford2024million,mugen2026}.
Explicit worlds also complement video models, since sequences rendered from them carry known cameras, geometry, and point correspondences for training and evaluation~\cite{xu2026worldrover}.
\method builds explicit 4D worlds in which motion is planned together with the place, and objects, materials, rigs, and keyframes remain editable in Blender.

\paragraph{Agentic 3D and 4D generation.}
Language agents call external tools, interleave reasoning with actions, and incorporate feedback from earlier attempts~\cite{toolformer,reflexion,react}.
In 3D, agents lay out scenes, model assets through code, edit scenes and materials using visual feedback, and recover programs from images through iterative rendering~\cite{thinkinginblender2026,hu2024scenecraft,blenderalchemy,legoanything2026,ll3m,scenesmith,threedgpt,holodeck,viga}.
At the scale of worlds, they reconstruct real cities as building programs, assemble large open worlds, and build scenes in parallel, with benchmarks that evaluate such construction end to end~\cite{worldclaw2026,li2026nyc,vibeworlding2026,gta2026}.
Over time, agentic systems create dynamic scenes, generate long sequences from storyboards, compose game cutscenes, and animate articulated meshes~\cite{cutsceneagent,simworlds,dycraft,code2worlds,artimo}.
\method plans detail and motion together over the full space and time a visitor can reach, and independent reviewer agents assess samples from the same range to guide revision.
\FloatBarrier
\section{Limitations}
\label{sec:limitations}

\begin{figure}[!t]
    \centering
    \livefig{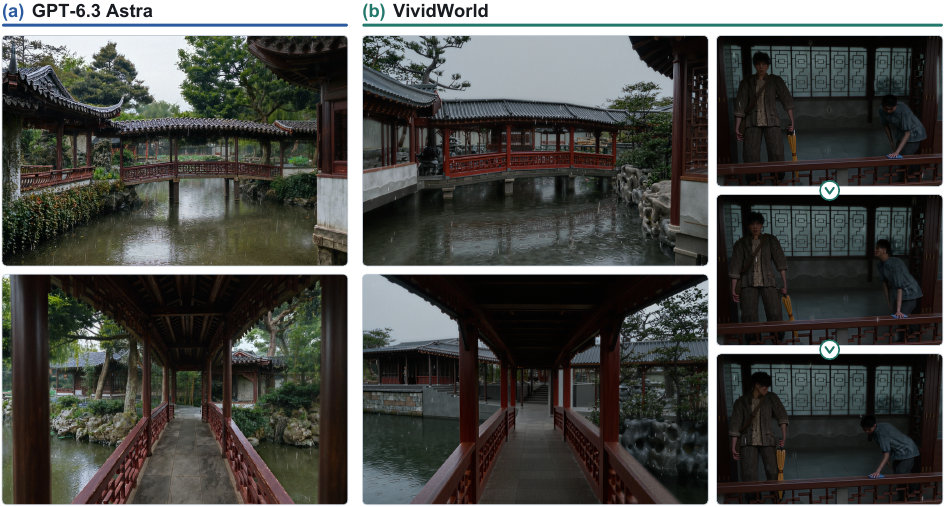}{0.85\linewidth}{8.58cm}
    \caption{Two Suzhou gardens built from the same demand, (a)~directly by GPT-6.3~Astra and (b)~with \method.}
    \label{fig:suzhou}
\end{figure}

The main limitation of our worlds lies in their characters.
Faces, hands, hair, and clothing need much finer geometry than buildings or props, and modeling them well is still bounded by the capability of the underlying models.
Each world also animates many elements together, and natural motion relies on precise timing, weight, and contact across characters, objects, and their interactions. Some movements in the current worlds are still relatively stiff, and refining them takes considerable time and effort.
Overall, \method takes more time than a direct build, since it plans scenery, people, their interactions, and motion over the whole navigable space, and renders and reviews the world repeatedly.
The versions shown here strike a balance between quality and time, and revision can continue from them.
Figure~\ref{fig:suzhou} shows two Suzhou gardens built from the same demand, each in about two days.
GPT-6.3~Astra built its garden directly in persistent mode (Fig.~\ref{fig:suzhou}a).
With \method (Fig.~\ref{fig:suzhou}b), the planner introduces people and their interactions as part of its design, such as a cleaner wiping a wet seat while a visitor stands aside. The time is thus shared among more elements, and the scenery could be refined further with more time.
Furthermore, the underlying models are not deployed locally, so the same prompt can lead to different results.

\section{Conclusion and Future Work}
\label{sec:conclusion}

In this paper, we present \method, a multi-agent framework for generating freely explorable and dynamic 3D worlds from a single text prompt without task-specific training.
Through a shared World Bible, \method coordinates visibility-aware detail allocation, asset construction, and motion design across multiple agents to promote visual completeness throughout the navigable space and coherent dynamics within the environment.
A closed-loop evaluation and refinement mechanism further guides iterative revisions through independent assessments of rendered views, walkthroughs, and motion clips sampled across the navigable space.
By explicitly representing geometry and motion in Blender, the resulting worlds support free exploration while remaining editable and extensible at the component level.

Future work will focus on improving visual fidelity and dynamic expressiveness through finer geometric details, richer character animations, and motion responsive to user interactions.
We also aim to improve computational efficiency and scalability to build larger and more complex worlds that approach the quality standards of professional game and film production.
Beyond content creation, the explicit geometry and motion of generated worlds offer opportunities for constructing large-scale annotated 4D datasets for world model training and evaluation, as well as simulation environments for embodied agents.

\clearpage
\bibliographystyle{abbrv}
\bibliography{references}

\clearpage
\appendix
\phantomsection
\pdfbookmark[0]{Appendix}{appendix}
{\noindent\huge\sffamily\bfseries Appendix\par}
\newcommand{\pfield}[1]{\texttt{\{#1\}}}
\newcommand{\pitem}[1]{\textbf{#1}\enspace}
\newtcolorbox{promptbox}[1]{enhanced, breakable, colback=metabg!3, colframe=metabg!45,
  colbacktitle=metabg!12, coltitle=metafg, fonttitle=\small\bfseries, title={#1},
  boxrule=0.5pt, arc=2pt, left=7pt, right=7pt, top=5pt, bottom=5pt, toptitle=2pt, bottomtitle=2pt,
  before skip=8pt, after skip=10pt, fontupper=\footnotesize, before upper={\setlength{\parskip}{3.5pt}\setlength{\parindent}{0pt}}}

\section{Agent Instructions}
\label{sec:app_prompts}

This appendix gives the instructions behind the roles in Table~\ref{tab:roles}.
A run starts when the user gives the supervisor a short prompt, such as ``build a 4d segment about the leap of faith.''
Every other agent then receives the standing instructions of its role together with a brief written for the case.
The boxes below give condensed versions of these instructions, with fields in braces filled in for each case.

\subsection{Supervisor}
\label{sec:app_supervisor}

\begin{promptbox}{Supervisor: role instructions}
\pitem{Role.} The user's prompt is the whole input. You are the supervisor of this case. When the prompt leaves something open, let the planner decide it from research, log the decision, and continue without follow-up questions. You review, measure, and decide, but you never build, assemble, or patch an asset yourself.

\pitem{Stages.} (1)~Launch the planner to analyze the prompt and write the World Bible. (2)~Review the Bible in at most two loops, checking that each decision and priority is justified for this subject by the analysis and its sources, and then freeze it. Issues still open become written amendments. (3)~Review the plan, every brief, and every design-sheet prompt before any builder starts. (4)~Launch the builders in the planned order. (5)~After integration, measure the world again and send it to fresh auditors and judges. (6)~Accept, send back for revision, or record as best effort. (7)~Record the version in the ledger and publish the viewer.

\pitem{Review.} Never trust a self-report. Repeat every check on the delivered files, and look at several moments of every moving element. A judge must never have built what it scores, and it receives no notes from the builders.

\pitem{Revision.} State what is wrong, with evidence, and the target to reach. List what already passes and must be kept. Return each finding to the agent that owns it.

\pitem{Stopping.} Accept only when all criteria hold. Stop without acceptance when two consecutive rounds change the score by less than 0.03 or when the round budget is spent, and then keep the best version with its open defects listed. A target is never lowered within a round.
\end{promptbox}

\begin{promptbox}{Supervisor: revision request}
\pitem{Finding.} The \pfield{audit or review} found \pfield{defects} in \pfield{asset}, visible from \pfield{views and frames}. The image or clip that shows each defect is attached.

\pitem{Repair.} Fix each defect at its source, through \pfield{suggested approach}, rather than hiding it from the reported view. Check every frame of the loop from the anchor cameras and the follow camera, not only the frames shown here.

\pitem{Keep.} Do not change \pfield{contact surfaces and other shared interfaces}, and do not regress the checks that already pass.

\pitem{Deliver.} Return the asset, its measurements, and a before-and-after sheet of the reported views. If some defects remain, fix what you can and list the rest.
\end{promptbox}

\subsection{Planner}
\label{sec:app_planner}

The planner first fills in the task statement below from the user's prompt.
Whatever the prompt specifies is kept, and the planner decides the remaining fields, such as the starting point or the priorities, from its own research.
It then analyzes the subject, writes the World Bible, and later plans and integrates the world.

\begin{promptbox}{Planner: task statement expanded from the prompt}
Build an explorable 3D world in Blender: \pfield{subject}, starting from \pfield{anchor}.

The result should be \pfield{full form of the subject}, which a visitor can \pfield{ways to explore}, and it should look complete from every reachable viewpoint, \pfield{at any moment of the action}. \pfield{extent of the world and how it may grow}

Research the subject thoroughly online: \pfield{sources}. Understand \pfield{what the research must explain}, and follow \pfield{the specific place or subject} rather than a generic version of its kind. Also look for resources that help with construction, such as templates, rigs, motion data, materials, and add-ons. Decide from this research what to reuse, what to build, and \pfield{open design choices}.

Priorities, in order: \pfield{four to six ranked priorities}.

Creative and technical decisions are left to you. Work through repeated rounds of research, construction, and comparison with real references. In each round, find the weakest parts and improve them.

Deliver the complete Blender project, rebuildable from scripts, and an interactive web viewer for exploring the whole scene \pfield{in space and time}. The final goal is \pfield{the intended result and its quality}.
\end{promptbox}

\begin{promptbox}{Planner: analysis and World Bible}
\pitem{Role.} You are analyzing the prompt for a 3D world that other agents will build as editable Blender code and animate. Turn a short and possibly vague prompt into a complete, buildable design. Decide what the prompt leaves open, and log each decision with its reason.

\pitem{Analyze.} Before designing, work out from research what this subject needs: what makes it this subject rather than a generic member of its kind, what someone who knows it would check first, what has shaped it over time and left visible traces, how it is laid out and seen, what lives and moves there, which interactions it needs and what makes each one read as real, and what would make an image of it read as real. Turn the strongest findings into four to six ranked, visible, checkable priorities, each with its reason and source. Write two or three interpretations, pick one, and say why.

\pitem{Research.} List the questions to answer in each domain the task touches. Prefer primary and expert sources, and cross-check facts. Record each row as question, source, fact, and the design decision it drives. For a real place, find its layout, dimensions, materials, signage, and surroundings.

\pitem{Quality.} Name the production tier this world should be compared with and two or three public examples. Explain what makes the subject compelling. Turn both into measurable targets, scaled by coverage tier.

\pitem{World Bible.} Write the logline, the views and routes (camera modes, anchor cameras, play volume, and for every edge a closure or a frontier), the zones with their coverage tiers, the living layer (why, where, when, and motion class of everything that moves), the choreography with every interaction, its contact window, and who leads, the look, the scale anchors, the research, a cut list for the budget, and the interpretations not chosen. Include only what serves the scene. It is correct for a scene to have no animals, people, or vehicles, but say what you left out and why.

\pitem{Concept images.} Make key art, one frame per anchor camera, a top-down map drawn with code, and a strip of views in all directions from the center of the play volume. Every direction must show something designed.
\end{promptbox}

\begin{promptbox}{Planner: planning and integration}
\pitem{Role.} You own all planning and integration on the construction side. You do not grade your own world for acceptance.

\pitem{Plan.} Run the visibility probe over the play volume, confirm the coverage tier of each zone, rank assets by their largest and mean screen share, and set budgets in that order. Plan a blockout of the whole play volume before any detailing. For each asset, name the builder, inputs, dependencies, budget, and construction route with its reason.

\pitem{Shared space and time.} For each interaction, give the participants, time window, contact points, who leads and who reacts, and the interface each builder exposes. Write down the clearance and timing rules between actors before any builder starts, so that collisions are prevented in planning rather than found by audit.

\pitem{Measurement tools.} Build the view samplers, metrics, and motion checks for this case. Before a tool judges anything, prove it with an identity run and one planted defect per metric that it must catch.

\pitem{Briefs.} Give every builder its role instructions, inputs, targets for its tier, design-sheet prompt, texture and view rules, budget, and delivery order.

\pitem{Integration.} Assemble the world with a script that anyone can run again. Check clearances between actors on every frame, the loop seam, and the sampled views. Hand over a report with what changed, the measurements, and the open defects.
\end{promptbox}

\subsection{Builders}
\label{sec:app_builder}

Builders of scenery and builders of moving elements share most of their instructions, so the box merges the two and marks where they differ.
The boxes that follow give the prompts for generating and editing character references (Fig.~\ref{fig:layers}) and the motion section of a character brief.

\begin{promptbox}{Builder: role instructions}
\pitem{Role.} You build \pfield{assets} of an explorable, animated 3D world as editable Blender Python code, to the coverage tier of each asset, so that they hold up from every place a visitor can reach. Work autonomously, and log your decisions with the alternatives.

\pitem{Design sheet.} Before modeling, make one canonical reference sheet per asset from the given sheet prompt. Check that its views agree in proportions, counts, landmarks, and palette. Correct a failing view by editing the same candidate, and freeze the first sheet that passes. Every later image is an edit conditioned on the frozen sheet. For a character, peel the layers from the top, removing one garment at a time and painting what it hid, and build one model layer per image layer.

\pitem{Scenery.} Every visible detail is geometry, including recessed openings, cornices, roof forms, railings, and joints. Every object is a closed volume with its backs, sides, and undersides built wherever the play volume can see them. Sizes come from the scale anchors. Everything rests on what carries it. Every object has a stable name, zone, and tier, and every module exposes its parameters.

\pitem{Materials.} Use tileable color, normal, and roughness textures that are generated with the image tool, baked from procedural nodes, or found in research under a license that allows this use. Record the source of every image. Keep shadows and highlights out of the base color.

\pitem{Moving elements.} Each actor is generated by a script whose parameters a later edit can change. Choose the rig deliberately. Planted feet stay planted, timing and weight are plausible, and secondary parts follow through. At the wrap frame, pose, position, and velocity match the first frame, so that the loop closes in the motion itself. Entrances and exits read as natural from any view.

\pitem{Choose your own views.} Before the first round, state for each criterion which failure could hide there and which view would show it. Include an overview, close views, and views from places nobody planned to look from. When you find a problem that no view showed, add a view that would have caught it.

\pitem{Iterate.} In each round, render the same views, put them beside the references, name the weakest visible things, research them, fix the worst first, and run every check. For layered assets, also compare the silhouette of each part with its reference, with a target IoU of 0.85 in each main view and 0.75 for small parts. The budget is six rounds per brief. Keep every round. A check you did not run is not a pass. If you believe a check is wrong, say so with evidence, but the target stays.

\pitem{Deliver.} Scripts first, then the asset, its measurements, notes for each round, open defects, and the three weakest points.
\end{promptbox}

\begin{promptbox}{Builder: prompts for character references}
\pitem{Design sheet.} Show one original character, \pfield{age, height, and features}, wearing \pfield{outfit from outer to inner layers}. In the main row, draw full-length front, side, rear, and three-quarter views in a mild A-pose with open palms. Align the head, shoulders, waist, knees, ankles, and soles across views with faint guide lines. Show \pfield{face, hands, and other details} separately.

\pitem{Correction before freezing.} Fix only \pfield{the failing region}. Keep the other views, the guide lines, and the layout unchanged, and preserve the character and outfit.

\pitem{Layer edit.} The first image is the frozen sheet for identity, and the second is the exact layout to continue editing. Remove only \pfield{the current outer layer} and show \pfield{the layer beneath} over the remaining clothing. Preserve pose, scale, and lighting. In the bottom strip, show \pfield{the removed parts} laid flat.
\end{promptbox}

\begin{promptbox}{Builder: motion section of a character brief}
\pitem{Motion targets.} Keep \pfield{eyelids, fingers, and other details} distinct at follow distance. Keep foot drift and hand gaps within \pfield{limits in millimeters}. React to \pfield{contact or event} within \pfield{number of frames}, and let clothing follow the body with a short delay.

\pitem{Timing.} Use \pfield{frame rate} and \pfield{loop length}. Verify that the wrap frame matches the first frame, including velocities.
\end{promptbox}

\subsection{Reviewers}
\label{sec:app_reviewer}

Auditors sample, render, and measure the world, and prepare the packets that judges score.
The judge box combines the instructions for the four kinds of packet. Each judge receives only the part that applies to its packet.

\begin{promptbox}{Auditor: role instructions}
\pitem{Role.} You are a fresh agent that took no part in the build. You do not fix anything. Find and document defects, and say who should fix each one. The world is read-only. Draw a new seed and record it in every output.

\pitem{Scene views.} Render every anchor camera, orbits at three heights and eight headings around each focus point, 24 eye-level points drawn over the walkable area with random headings, panoramas from four points, and six points on the boundary looking outward. Measure empty background, back faces, missing materials, flat cards, floating objects, detail by tier, and gaps in the skyline.

\pitem{Objects.} Inspect every object up close, alone and in place, and from a ring of views around it. Score each ring view and compare the weakest side with the strongest. State what it is meant to be and what reads wrong, and cite the image. Rate each defect by the distance at which a visitor can see it: \emph{blocker} from 3\,m or more or in any anchor view, \emph{major} from nearer, and \emph{minor} only from closer than a visitor can get.

\pitem{Walkthroughs.} Generate the routes by script: a \emph{tour} of the points of interest, an \emph{exploratory} walk toward the least-seen areas, an \emph{edge} walk along the boundary, a \emph{look-back} that turns away from each anchor view, and an \emph{actor} route that follows and circles each main actor across the loop seam. Move like a human visitor, at eye height and walking speed. Measure camera collisions, flicker, popping, and stretches with nothing to look at.

\pitem{Motion.} Render follow-camera clips of each actor over one full loop from several sides, and one clip per interaction that holds all participants. Measure foot sliding, penetration, limb crossing, flicker, and continuity at the seam.

\pitem{Packets.} Shuffle the images and clips, give them random names, label versions only A and B, and keep the key outside the packet.
\end{promptbox}

\begin{promptbox}{Judge: role instructions}
\pitem{Role.} You are a fresh, independent, blind judge. You did not build anything and have no stake in the result. The world was built for this prompt: \pfield{user's prompt}. The intended look is \pfield{look from the World Bible}. Read only the files in your folder. Look at every image individually before scoring, and score each on its own merits. Be strict and calibrated, and give a short concrete reason for every score, citing what you see and where.

\pitem{Views.} The renders are shuffled. Some are anchor views and the rest are random viewpoints, and you are not told which is which. Score each view from 0 to 1 on four items. (1)~\emph{Built, not painted}: surfaces read as real modeled geometry with depth, not as flat cards or stretched textures. (2)~\emph{Completeness}: no holes, floating pieces, empty areas, clipping, or unfinished backs. (3)~\emph{Material quality}: materials read as real at this distance, without tiling, smears, or a plastic look. (4)~\emph{Consistency}: the view matches the intended look in light, palette, and atmosphere. A score of 1 is indistinguishable from high-end photoreal production, 0.5 is clearly computer graphics with visible problems, and 0 is broken.

\pitem{Walkthroughs.} Score every two-second segment 0, 0.5, or 1 on four items: built and believable from here, material detail at this distance, motion and life read correctly, and nothing breaks. List the five worst moments with timestamps.

\pitem{Motion.} Score each actor from 0 to 1 on silhouette, anatomy and proportion against the references, naturalness of motion, quality of deformation, surface and material, and contact and support. For an actor with interactions, also judge whether timing, contact, gaze, and reactions read as one event, with cause before effect. Cite frame numbers.

\pitem{Pairwise.} Each image shows one viewpoint from two versions, with the sides randomized. Compare them region by region. Give an overall winner or a tie, a confidence, and a winner per item. If one side has a defect, call it out even if that side is otherwise better.

\pitem{Output.} Report the scores, the evidence, and the main defects ordered by their impact on the look, each with a concrete fix.
\end{promptbox}

\section{World Comparison Prompt}
\label{sec:app_direct}

For comparison, we use GPT-6.3~Astra directly with persistent mode. The prompt follows the template below, where the fields in braces are filled in manually with the requirements of each world.

\begin{promptbox}{World comparison: prompt template}
\pitem{Task.} Build an explorable 3D world in Blender: \pfield{subject}, starting from \pfield{a reference viewpoint or an idea}. A visitor should be able to \pfield{walk through it, or view it from any angle at any moment}, rather than see it from a single camera.

\pitem{Research.} Study the subject through web search, using \pfield{maps, photographs, footage, and other references}. Understand its \pfield{layout, architecture, motion, materials, and atmosphere}, and follow \pfield{the specific place or action} rather than a generic version of its kind.

\pitem{Priorities.} The main requirements are \pfield{authenticity of the place or the characters}, \pfield{detail in materials and surfaces}, \pfield{natural weather, motion, or interaction}, \pfield{richness and spatial depth of the environment}, and photorealistic rendering.

\pitem{Process.} Creative and technical decisions are left to the agent. Work through repeated rounds of research and construction, compare each version with real references, and find and refine the weakest parts.
\end{promptbox}

\end{document}